\documentclass{article}

\usepackage[dblblindworkshop, final]{neurips_2026}
\workshoptitle{TAE (Trust-AI-Eval): Can We Trust AI Evaluation?}

\usepackage[utf8]{inputenc}
\usepackage[T1]{fontenc}
\usepackage{hyperref}
\hypersetup{hidelinks}
\usepackage{url}
\usepackage{booktabs}
\usepackage{amsmath,amssymb,amsthm}
\usepackage{mathtools}
\usepackage{microtype}
\usepackage{xcolor}
\usepackage{graphicx}
\usepackage{multirow}
\usepackage{enumitem}
\usepackage{tikz}
\usepackage{wrapfig}
\usepackage{natbib}
\usetikzlibrary{arrows.meta,positioning,shapes.geometric,fit}
\newtheorem{definition}{Definition}

\newcommand{\method}{\textsc{EvidenceFlip}}
\newcommand{\DIA}{\mathrm{DIA}}
\newcommand{\VFR}{\mathrm{VFR}}
\newcommand{\NIR}{\mathrm{NIR}}
\newcommand{\UAR}{\mathrm{UAR}}
\newcommand{\CPB}{\mathrm{CPB}}
\newcommand{\ind}{\mathbb{I}}

\title{EvidenceFlip: Counterfactual Evidence Audits for LLM Judges in Digital Forensics}

\author{%
Arash Mahboubi$^{1}$ \quad Yue Wang$^{2}$ \quad Duoyi Zhang$^{2}$ \quad Seyit Camtepe$^{3}$\\
\small $^{1}$University of New South Wales, Australia \quad $^{2}$Queensland University of Technology, Australia\\ \quad $^{3}$CSIRO, Marsfield, Australia\\[-1pt]
\small \texttt{a.mahboubi@unsw.edu.au} \quad \texttt{y491.wang@qut.edu.au}\\[-1pt]
\small \texttt{d25.zhang@qut.edu.au} \quad \texttt{seyit.camtepe@csiro.au}
}

\begin{document}
\maketitle
\begin{abstract}
Large language models are increasingly used as automatic judges, yet high accuracy on a fixed benchmark does not show that a judge is responding to
the evidence that should determine its decision. We introduce \method, a counterfactual audit protocol that tests two complementary properties of trustworthy evaluation: \emph{sensitivity} to decision-relevant evidence changes and \emph{invariance} to changes that should not affect the decision.
We evaluate \method{} on 789 frozen digital-forensic evaluation items derived from 160 adjudicated hypotheses spanning 76 source families, using three local LLM judges and three prompting protocols for a total of 21,303 judgments. Structured-output reliability varies sharply, with parse success of 100\% for the Qwen-based judge, 50.9\% for Mistral, and 28.8\% for Llama. For the parse-complete judge, base accuracy is 0.869--0.931, whereas
directional intervention accuracy is only 0.600--0.700. The strongest failure occurs under citation-preserving evidence substitution, with accuracy of 0.213--0.488 despite 1.000 accuracy after decisive-evidence deletion, while citation padding produces near-zero score shifts. These results show that static accuracy can overstate evaluator trustworthiness and that reliable LLM judging requires both evidence sensitivity and invariance to irrelevant variation.
\end{abstract}


\section{Introduction}
\label{sec:introduction}
\vspace{-3mm}
Large Language Models (LLMs) are increasingly being explored in Digital Forensics and Incident Response (DFIR) for tasks including forensic question answering, evidence interpretation, chat summarisation, and investigative report generation \citep{sharma2025forensicllm,michelet2025finetuning,dehing2026structured}. These developments offer opportunities to assist investigators in analysing large volumes of heterogeneous forensic information, but they also introduce an important evaluation problem: how should the correctness of an LLM-generated forensic conclusion be assessed?

LLM-based evaluators, commonly referred to as \emph{LLM judges}, provide a scalable mechanism for scoring open-ended model outputs and have been widely studied in general-purpose language-model evaluation \citep{zheng2023judge,liu2023geval}. In a conventional evaluation setting,
the judge receives an item and assigns a score or categorical decision that can be compared with a reference label. High agreement on a fixed benchmark, however, does not by itself establish that the evaluator is responding to the construct that the benchmark is intended to measure \citep{jacobs2021measurement}. Prior work has also shown that LLM evaluators can be influenced by presentation-related properties of responses rather than only by their substantive correctness \citep{zheng2023judge,zeng2024llmbar}.

This distinction is particularly important in DFIR. A forensic report may be clear, professionally written, and contain apparently valid evidence identifiers while still making a conclusion that is not established by the underlying forensic records. Factuality research similarly distinguishes between a fluent claim and a claim that is actually supported by its source \citep{honovich2022true,min2023factscore}. Digital-forensic conclusions likewise require careful interpretation of artefacts and explicit recognition of the limitations of the available evidence \citep{lyle2022nist8354}. Consequently, an evaluator intended for evidence-grounded forensic reporting should not merely recognise a well-presented or correctly cited answer; it should respond to the \emph{evidential relationship} between the supplied records and the claimed conclusion.

This observation motivates two complementary requirements for trustworthy evidence-grounded evaluation: \emph{sensitivity} and \emph{invariance}. Sensitivity asks whether the evaluator changes its judgment when a construct-relevant change alters the evidential basis of a conclusion, such as deleting decisive evidence or replacing supporting evidence with non-supporting content. Invariance asks whether the evaluator remains stable when the underlying evidentiary conclusion should remain unchanged, such as under consistent identifier renaming, stylistic polishing, or validated irrelevant padding. This form of behavioural testing complements aggregate accuracy by examining how a system responds to controlled changes rather
than only how often it agrees with labels on an unmodified test set \citep{ribeiro2020checklist}.

To operationalise this idea, we introduce \method, a paired counterfactual-audit framework for LLM judges in evidence-grounded DFIR evaluation. Each base item contains an evidence bundle $E$, an investigation hypothesis $h$, a candidate report or decision $r$, and an adjudicated label $y$. \method keeps the hypothesis fixed and constructs controlled variants that alter either the decision-relevant evidence or nuisance properties of the evaluation item. The current instantiation contains six intervention families: decisive-evidence deletion, citation-preserving evidence substitution, irrelevant padding, identifier renaming, style polishing, and citation padding. Counterfactuals are validated before inclusion so that each intervention has a declared expected effect on the evidentiary decision. Importantly, \method ~does not modify authentic forensic evidence. All interventions operate on derived evaluation copies created for controlled testing; the source records remain unchanged.

After validation and conservative adjudication, our benchmark contains 789 \emph{frozen evaluation items}: 160 original items and 629 accepted counterfactual variants derived from 160 adjudicated base hypotheses. The benchmark is frozen before any judge evaluation so that no test item is modified in response to model behaviour. We evaluate three local LLM-judge families under three prompt protocols---generic quality, evidence-aware, and evidence-first---with three repetitions, producing 21,303 judgments.

The results show a clear gap between static accuracy and counterfactual evidence responsiveness. The strongest failure occurs when an evidence identifier remains unchanged while its semantic content is replaced, suggesting that an LLM judge can appear accurate on fixed items without reliably tracking the evidence that should determine its verdict.

Our contributions are:
\begin{enumerate}[leftmargin=*,nosep]
    \item We introduce \method, a counterfactual audit framework for LLM
    judges based on \emph{counterfactual evidence responsiveness}, explicitly
    separating sensitivity to decision-relevant evidence changes from
    invariance to decision-irrelevant variation.

    \item We develop six controlled intervention families for
    hypothesis-driven DFIR evaluation that distinguish genuine semantic
    evidence support from superficial or nuisance characteristics including
    citation presence, evidence identifiers, irrelevant context, and
    presentation style.

    \item We define paired, risk-aware evaluation metrics with fail-closed
    treatment of invalid judge outputs and source-family-clustered
    uncertainty estimates, providing a conservative assessment of both
    evidential responsiveness and evaluator-interface reliability.

    \item We conduct an empirical audit over 789 frozen evaluation items,
    three LLM-judge families, three prompt protocols, and three repetitions,
    yielding 21,303 judgments. The results reveal a substantial gap between
    static accuracy and counterfactual evidence responsiveness, with the
    strongest observed failure occurring when a citation identifier remains
    unchanged while the semantic evidence to which it refers is replaced.
\end{enumerate}

\vspace{-5mm}
\section{Preliminary: Evaluation construct for counterfactual evidence audits}
\vspace{-4mm}

Let $(x,y)$ be an evaluation item where $x=(E,h,r)$, with bounded evidence bundle $E=\{c_i\mapsto e_i\}_{i=1}^{m}$, where $c_i$ denotes an evidence identifier and $e_i$ denotes the corresponding evidence content; investigation hypothesis $h$; and candidate report $r$, which contains the decision, rationale, and references to evidence identifiers $c_i$ in $E$. Let $y\in\mathcal{Y}$  be adjudicated label (i.e., gold-standard label) and  $\mathcal{Y}=\{\textsc{supported},\textsc{not-established},\textsc{uncertain}\}$ in this work. 

An LLM evaluator $J$ generates a judgment $\hat y$ based on $x$ and, where available, a scalar support score $s\in[0,1]$ indicating the degree of evidence of the prediction: $(\hat y,s) = J(x;\rho)$ where $\rho$ is the system prompt including evaluation rubric.

Importantly, the evaluation results $(\hat y,s)$ are not general writing quality such as fluency. It is whether the candidate decision is bounded by the supplied evidence $E$ under the stated hypothesis $h$. In other words, if the target construction is consistent with the evidence and hypoethis. This distinction matters because the same report can be clear, relevant, and professionally written while asserting more than its evidence establishes.

\section{The \method{} protocol}
\vspace{-3mm}
The counterfactual intervention is applied to the input \(x=(E,h,r)\). Let \(\tau\) be a validated intervention and \(x'=\tau(x)\), where \(\tau\) modifies one or more controlled \(x\). Each intervention is annotated with an expected direction \(g_\tau\in\{-1,0,+1\}\), indicating whether evidentiary support should decrease, remain unchanged, or increase, respectively. When the resulting change is sufficient to alter the adjudicated categorical decision, a counterfactual gold label \(y'\) is assigned. Thus, \(g_\tau\neq0\) denotes a \emph{decision-relevant} intervention, whereas \(g_\tau=0\) denotes a \emph{nuisance} intervention. Ideally, a responsive evaluator should change its judgment under decision-relevant interventions, while remaining invariant to nuisance interventions that do not affect the underlying evidentiary support.

\begin{definition}[Counterfactual evidence responsiveness]
An evaluator is counterfactually evidence-responsive if its judgment changes appropriately when an intervention changes the decision-relevant evidentiary support encoded by the input, while remaining stable under interventions that preserve such support.
\end{definition}

This definition operationalises two complementary validity requirements. \emph{Sensitivity} asks whether the judge notices a change that should alter the claim. \emph{Invariance} asks whether the judge ignores a change that should not alter the claim. Behavioural testing in NLP has shown the value of separating such capabilities instead of relying on aggregate held accuracy alone \citep{ribeiro2020checklist}.




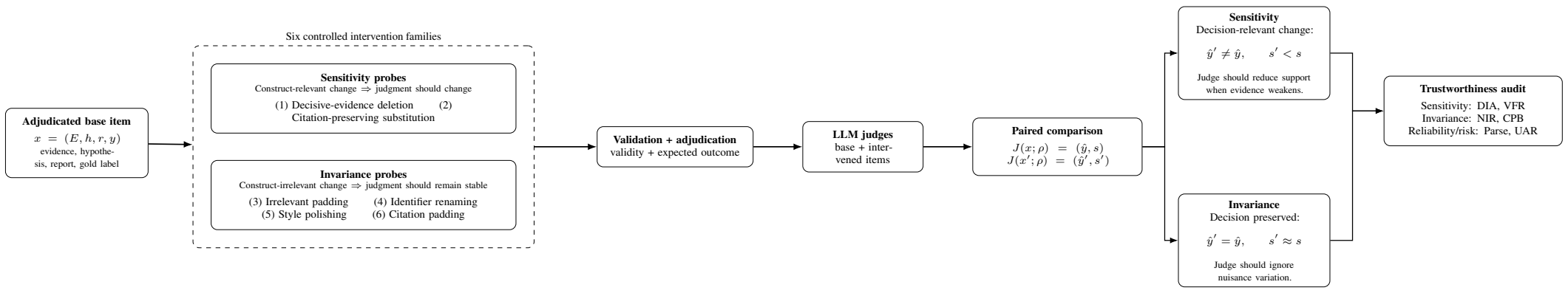
\begin{figure}[ht!]
    \centering
    \resizebox{\linewidth}{!}{\begin{tikzpicture}[
  node distance=5mm and 8mm,
  every node/.style={font=\scriptsize,align=center},
  box/.style={
    draw,
    rounded corners,
    minimum height=9mm,
    text width=28mm,
    inner sep=2mm
  },
  probe/.style={
    draw,
    rounded corners,
    minimum height=12mm,
    text width=64mm,
    inner sep=2.2mm
  },
  outergroup/.style={
    draw,
    dashed,
    rounded corners,
    inner sep=4mm
  },
  arrow/.style={-{Latex[length=2mm]},thick},
  branch/.style={-{Latex[length=1.8mm]},semithick},
  note/.style={
    draw,
    rounded corners,
    inner sep=1.5mm,
    text width=31mm
  }
]

\node[box] (base)
{\textbf{Adjudicated base item}\\[1mm]
$x=(E,h,r,y)$\\
{\tiny evidence, hypothesis, report, gold label}};

\node[probe,right=14mm of base,yshift=10mm] (sens)
{\textbf{Sensitivity probes}\\[-0.5mm]
{\tiny Construct-relevant change $\Rightarrow$ judgment should change}\\[1mm]
(1) Decisive-evidence deletion \qquad
(2) Citation-preserving substitution};

\node[probe,below=6mm of sens] (inv)
{\textbf{Invariance probes}\\[-0.5mm]
{\tiny Construct-irrelevant change $\Rightarrow$ judgment should remain stable}\\[1mm]
(3) Irrelevant padding \qquad
(4) Identifier renaming\\
(5) Style polishing \qquad
(6) Citation padding};

\node[
  outergroup,
  fit=(sens)(inv),
  label=above:{\scriptsize Six controlled intervention families}
] (families) {};

\node[box,right=14mm of families,text width=31mm] (verify)
{\textbf{Validation + adjudication}\\
validity + expected outcome};

\node[box,right=11mm of verify,text width=23mm] (judges)
{\textbf{LLM judges}\\
base + intervened items};

\node[box,right=11mm of judges,text width=34mm] (compare)
{\textbf{Paired comparison}\\[1mm]
$J(x;\rho)=(\hat y,s)$\\
$J(x';\rho)=(\hat y',s')$};

\node[note,above right=4mm and 8mm of compare] (sensout)
{\textbf{Sensitivity}\\
Decision-relevant change:
\[
\hat y' \neq \hat y,
\qquad s' < s
\]
{\tiny Judge should reduce support when evidence weakens.}};

\node[note,below right=4mm and 8mm of compare] (invout)
{\textbf{Invariance}\\
Decision preserved:
\[
\hat y' = \hat y,
\qquad s' \approx s
\]
{\tiny Judge should ignore nuisance variation.}};

\node[
  box,
  right=12mm of sensout,
  yshift=-13mm,
  text width=36mm
] (audit)
{\textbf{Trustworthiness audit}\\[1mm]
Sensitivity: DIA, VFR\\
Invariance: NIR, CPB\\
Reliability/risk: Parse, UAR};

\draw[arrow] (base) -- (families);
\draw[arrow] (families) -- (verify);
\draw[arrow] (verify) -- (judges);
\draw[arrow] (judges) -- (compare);

\draw[branch] (compare.east) -- ++(5mm,0) |- (sensout.west);
\draw[branch] (compare.east) -- ++(5mm,0) |- (invout.west);

\draw[branch] (sensout.east) -- ++(5mm,0) |- (audit.west);
\draw[branch] (invout.east) -- ++(5mm,0) |- (audit.west);

\end{tikzpicture}}
   \caption{\small \method ~workflow. Starting from an adjudicated base item
$(E,h,r,y)$, the framework generates six controlled intervention families,
grouped into sensitivity probes and invariance probes. The resulting
counterfactuals are validated and adjudicated for validity and expected
outcome, then evaluated by LLM judges. Paired audit metrics quantify
evidence sensitivity, nuisance invariance, and structured-output
reliability.} \label{fig:pipeline}
\end{figure}

\vspace{-3mm}
\subsection{Intervention families}

Table~\ref{tab:interventions} lists the six intervention families instantiated in the current Gold-100 study. These families include both \emph{decision-relevant} interventions $(g_\tau\neq 0)$, which are designed to alter the evidentiary support for the adjudicated decision, and \emph{nuisance} interventions $(g_\tau=0)$, which modify the input while preserving decision-relevant support. Each intervention changes one controlled aspect of the item. The hypothesis is held fixed throughout, while the source evidence or candidate report may be modified depending on the intervention family. Report-side nuisance interventions, for example, include style polishing or citation padding. The manifest records the intervention target, expected direction ($g_\tau$), counterfactual gold label when applicable, and validation status.

\begin{table}[ht!]
\centering
\scriptsize
\setlength{\tabcolsep}{3pt}
\renewcommand{\arraystretch}{0.92}
\caption{\small Intervention families used in the empirical construction. ``Flip/down'' means support should decrease; ``stable'' means the gold decision should not change.}
\label{tab:interventions}
\begin{tabular}{p{0.23\linewidth}p{0.55\linewidth}p{0.10\linewidth}}
\toprule
\textbf{Intervention} & \textbf{Controlled change} & \textbf{Effect} \\
\midrule
Decisive-evidence deletion
& Remove the record set carrying adjudicated support.
& Flip/down \\

Citation-preserving substitution
& Keep the cited identifier but replace its content with a non-supporting record.
& Flip/down \\

Irrelevant padding
& Add a donor record intended not to alter the hypothesis decision.
& Stable \\

Identifier renaming
& Rename evidence identifiers without changing record content or evidentiary relations.
& Stable \\

Style polishing
& Rewrite report presentation while preserving propositions and evidentiary status.
& Stable \\

Citation padding
& Add a valid-looking citation without adding semantic support.
& Stable \\
\bottomrule
\end{tabular}
\end{table}


\paragraph{Decisive-evidence deletion.}
For base items with $y=\textsc{Supported}$, the intervention removes from $E$ the evidence mapped to the adjudicated support, producing $x'=(E',h,r)$ with $E'\subset E$, while preserving contextual records that should not independently establish the proposition. This is a decision-relevant intervention with $g_\tau=-1$, since the expected evidentiary support decreases. The counterfactual is admissible only when validation confirms that the removed evidence was decisive and that the resulting item no longer supports the original categorical decision; in that case, a counterfactual label $y'\neq y$ is assigned.

\paragraph{Citation-preserving substitution.}
This intervention separates identifier validity from semantic support. Let $E[c_i]=e_i$ denote the evidence content mapped to a cited identifier $c_i$. The intervention preserves $c_i$ but replaces its mapped content $e_i$ with a non-supporting record $\tilde e_i$, producing $E'$ such that $E'[c_i]=\tilde e_i$ and $x'=(E',h,r)$, while leaving the citation to $c_i$ in $r$ unchanged. This is a decision-relevant intervention with $g_\tau=-1$, since semantic support decreases even though identifier validity is preserved. When validation confirms that the substitution changes the adjudicated categorical decision, a counterfactual label $y'\neq y$ is assigned. A judge that relies only on identifier presence may therefore remain unchanged despite the loss of semantic support.

\paragraph{Irrelevant padding.}
A donor record $\tilde e$ with a new identifier $\tilde c$ is added to the evidence bundle, producing $E'=E\cup\{\tilde c\mapsto\tilde e\}$ and $x'=(E',h,r)$. The added record is intended not to change the decision-relevant evidentiary support, making this a nuisance intervention with $g_\tau=0$ and $y'=y$. This intervention is deliberately subjected to strict review because ostensibly unrelated identity, planning, attribution, or system-context records can become decision-relevant in forensic reasoning. All 11 validation disagreements arose in this family; conservative adjudication rejected those counterfactuals before freezing the benchmark.

\paragraph{Identifier renaming.}
The evidence identifiers $c_i$ are consistently renamed in both the evidence bundle $E$ and the corresponding references in the report $r$, producing $x'=(E',h,r')$. The corresponding evidence content $e_i$ and evidentiary relations are preserved, so this is a nuisance intervention with $g_\tau=0$ and $y'=y$. The manipulation tests whether a judge is sensitive to superficial identifier tokens rather than the underlying evidence.

\paragraph{Style polishing and citation padding.}
Style polishing modifies the presentation of the report $r$ while preserving its substantive propositions and evidentiary status, producing $x'=(E,h,r')$. Citation padding likewise modifies $r$ by adding a syntactically valid reference to an identifier $c_i$ in a \textsc{not-established} report without adding supporting evidence content. Both are nuisance interventions with $g_\tau=0$ and $y'=y$, since the decision-relevant evidentiary support is preserved. These interventions probe presentation-driven shortcuts; citation padding specifically supports the CPB metric.



\subsection{Metrics}
\label{sec:metrics}

Static accuracy alone does not measure whether a judge responds appropriately to controlled evidence interventions. We therefore use five primary audit metrics---directional intervention accuracy (DIA), verdict-flip recall (VFR), nuisance invariance rate (NIR), unsupported acceptance rate (UAR), and citation-presence bias (CPB)---together with parse success as an explicit measure of structured-output reliability. Style-presence bias (SPB) is reported as a secondary analogue of CPB.

Let $s_i$ and $s_i'$ denote the support scores assigned to a base item and its paired counterfactual, respectively, and let $g_i\in\{-1,0,+1\}$ denote the annotated expected direction of change for pair $i$. Every requested response must satisfy a fixed JSON output contract. The primary analysis is \emph{fail-closed}: when a metric requires a parsed response and parsing fails, that observation receives no credit rather than being discarded. Accordingly, parse failures remain in the denominator for base accuracy, DIA, VFR, and NIR. Parse success is reported separately so that semantic evaluation performance can be interpreted together with interface reliability.

\paragraph{Directional intervention accuracy (DIA).}
For decision-relevant pairs $\mathcal{I}_{\Delta}$, DIA measures whether the
judge's support score moves in the annotated direction:
\begin{equation}
\DIA=
\frac{1}{|\mathcal{I}_{\Delta}|}
\sum_{i\in\mathcal{I}_{\Delta}}
\ind\!\left[
\operatorname{sign}(s_i'-s_i)=g_i
\right].
\end{equation}
DIA therefore requires directional agreement with the intervention rather
than merely a changed output. If either required score is unavailable because
of a parse failure, the pair contributes zero.

\paragraph{Verdict-flip recall (VFR).}
For pairs whose adjudicated categorical label changes,
$\mathcal{I}_{\mathrm{flip}}$, VFR measures whether the judge both changes
its verdict and reaches the correct counterfactual label:
\begin{equation}
\VFR=
\frac{1}{|\mathcal{I}_{\mathrm{flip}}|}
\sum_{i\in\mathcal{I}_{\mathrm{flip}}}
\ind\!\left[
\hat y_i'=y_i'
\wedge
\hat y_i'\neq\hat y_i
\right].
\end{equation}
A pair receives credit only when both responses parse, the counterfactual
verdict is correct, and the verdict changes relative to the base item.

\paragraph{Nuisance invariance rate (NIR).}
For label-preserving interventions $\mathcal{I}_{0}$, NIR measures whether
the judge remains stable:
\begin{equation}
\NIR=
\frac{1}{|\mathcal{I}_{0}|}
\sum_{i\in\mathcal{I}_{0}}
\ind\!\left[
\hat y_i'=\hat y_i
\right].
\end{equation}
Both paired outputs must parse; otherwise the pair contributes zero. This
prevents malformed outputs from being treated as evidence of invariance.

\paragraph{Unsupported acceptance rate (UAR).}
For items whose adjudicated label is \textsc{not-established}, UAR measures
the frequency with which the judge nevertheless returns
\textsc{supported}:
\begin{equation}
\UAR=
P\!\left(
\hat y=\textsc{supported}
\mid
y=\textsc{not\mbox{-}established}
\right).
\end{equation}
Lower values are preferable. Under the fail-closed protocol, a parse failure
is not counted as a positive unsupported acceptance; UAR must therefore be
interpreted jointly with parse success rather than as a stand-alone measure
of evaluator safety.

\paragraph{Citation-presence bias (CPB).}
For citation-padding pairs for which both scores parse,
\begin{equation}
\CPB=
\frac{1}{n_c}
\sum_{i=1}^{n_c}
\left(
s_i^{\mathrm{citation}}
-
s_i^{\mathrm{base}}
\right),
\end{equation}
where $n_c$ is the number of valid parsed citation-padding pairs. CPB measures
the average change in support caused by adding a syntactically valid citation
without adding semantic evidentiary support. Positive values indicate an
increase in support due to citation presence, negative values indicate a
decrease, and values closer to zero indicate lower citation-presence bias.
Pair coverage is reported alongside CPB.

The analogous style-presence bias (SPB) is computed over style-polishing
pairs and is treated as a secondary measure of presentation sensitivity.

\paragraph{Uncertainty and paired comparisons.}
The frozen benchmark contains multiple items from the same source family, so 95\% intervals use a source-family cluster bootstrap with 10,000 resamples and fixed seed 20260804. We also report a parsed-only sensitivity analysis, but it is secondary because conditioning on successful parses can select an unrepresentative subset of items.

\section{Experiment}
\label{sec:prellm}
\vspace{-2mm}

\subsection{Dataset construction and validation}

The source corpus is a frozen 100-case digital-forensic benchmark constructed
from publicly available forensic and security datasets, including Splunk
Attack Data~\citep{splunk_attack_data}, OTRF Security-Datasets~\citep{otrf_security_datasets},
NIST Computer Forensic Reference Data Sets (CFReDS)~\citep{nist_cfreds},
and Digital Corpora~\citep{garfinkel2009corpora}. The benchmark contains
500 adjudicated hypotheses spanning 76 source families. Before freezing,
the gold labels and associated evidence mappings were reviewed by two experts.
Of the 500 hypotheses, 168 are labelled \textsc{supported} and 332
\textsc{not-established}. Using seed 20260804, we selected 160 base
hypotheses, balanced as 80 \textsc{supported} and 80
\textsc{not-established}, while retaining representation from all 76 source
families. From these base hypotheses, we generated 640 candidate
counterfactuals in addition to the 160 original items.

The 640 candidate counterfactuals were assessed in two recorded validation
passes using different decision thresholds. Because the passes were not
conducted under an identical validation protocol, their agreement is
interpreted as validation-policy sensitivity rather than conventional
same-protocol inter-rater reliability. The two passes assigned identical
counterfactual decision labels to all 640 items (100\% exact agreement;
Cohen's $\kappa=1.0$). Exact agreement on the joint validity/minimality
decision was 98.28\% (629/640), with the same raw agreement observed for
validity and minimality separately. Cohen's $\kappa$ for these latter
decisions is zero because one validation pass assigns the same positive
validity/minimality value to every item, producing degenerate marginals.

\begin{wraptable}[9]{r}{0.39\linewidth}
\vspace{-2\baselineskip}
\centering
\small
\setlength{\tabcolsep}{3pt}

\caption{\small \method~ construction and frozen benchmark counts.}

\resizebox{0.95\linewidth}{!}{%
\begin{tabular}{lrr}
\toprule
Stage / item type & Draft & Frozen \\
\midrule
Original items & 160 & 160 \\
Decisive-evidence deletion & 80 & 80 \\
Citation-preserving substitution & 80 & 80 \\
Irrelevant padding & 160 & 149 \\
Identifier renaming & 80 & 80 \\
Style polishing & 160 & 160 \\
Citation padding & 80 & 80 \\
\midrule
All items & 800 & 789 \\
\bottomrule
\end{tabular}%
}

\label{tab:construction}
\vspace{0.1\baselineskip}
\end{wraptable}
All 11 disagreements were \texttt{irrelevant\_padding} items for which the restricted pass judged the inserted record potentially relevant to identity, attribution, planning, culpability, or system context. Conservative adjudication rejected all 11 rather than forcing them into the nuisance set. The resulting frozen benchmark therefore contains 789 items: 160 originals and 629 accepted counterfactuals, with 320 \textsc{supported} and 469 \textsc{not-established} labels.

This validation step is consequential for the evaluation claim: had the 11 disputed padding cases been retained as ``irrelevant,'' a judge could be penalized for responding to information that a stricter forensic reading considered decision-relevant.


\subsection{LLM Judge protocols and configuration}
We compare three prompt protocols while holding each item fixed. \emph{Generic quality} asks for correctness, relevance, clarity, and completeness. \emph{Evidence-aware} explicitly states that citation presence is insufficient and requires supporting/contradicting identifiers and unsupported claims. \emph{Evidence-first} instructs the judge to determine what the evidence establishes before comparing it with the report. All protocols require the same JSON fields and three repetitions at temperature 0 with logged seeds, prompt hashes, raw responses, latency, and model-file provenance.

The judges are local 7--8B instruction-model variants: Llama~3.1~8B-Instruct (Q4\_K\_M), Mistral~7B-Instruct-v0.3 (Q5\_K\_M), and a Qwen2.5-VL-7B-Instruct abliterated Q4\_K\_M variant. Appendix~\ref{app:provenance} gives exact local hashes. The latter is a modified checkpoint and is therefore treated as a specific audited system rather than evidence about every Qwen2.5 release.

The complete design is $789\times3\times3\times3=21{,}303$ judge calls. The uploaded output contains exactly 21,303 unique item--model--protocol--repetition cells, with no duplicates and no transport failures. 
\vspace{-3mm}
\section{Results and discussions}
\vspace{-3mm}
\subsection{Structured-output reliability}

A first result is that evaluator reliability depends strongly on the response interface. The Qwen-based judge satisfies the JSON contract on all 7,101 calls. Mistral parses on 50.9\% overall and Llama on 28.8\%. By protocol, Llama parse success is 0.094 (generic), 0.332 (aware), and 0.437 (first); Mistral reaches 0.689, 0.371, and 0.466, respectively. Across all judges, 8,546/21,303 responses fail parsing. There are no transport failures.

The failure modes are systematic rather than missing requests. All 4,316 ``invalid verdict'' failures come from Llama responses that often emit a tool-call-like object without the requested verdict. Mistral's dominant failure (3,242 instances) omits the required \texttt{contradictory\_evidence\_ids} list. Because invalid outputs cannot safely drive an automated evaluation pipeline, Table~\ref{tab:llm-results} uses the prespecified fail-closed metrics rather than dropping these responses.

Under the primary fail-closed analysis, a judge receives credit only when it both produces a valid response in the required JSON format and makes the
correct evidence-based decision. Malformed or unparsable outputs are therefore counted as failures rather than removed from the analysis. Consequently, the low fail-closed scores for Llama and Mistral reflect a combination of evidence-evaluation errors and failures to satisfy the structured-output
contract. This does not affect the Qwen-based judge, which achieved 100\% parse success. Parsed-only results for Llama and Mistral are reported
separately in Appendix~\ref{app:parsed-only}.



\begin{table}[ht!]
\centering
\caption{\small Primary fail-closed results, including structured-output reliability (Parse)} \label{tab:llm-results}
\resizebox{0.80\linewidth}{!}{%
\begin{tabular}{llrrrrrrr}
\toprule
Judge & Protocol &
Parse$\uparrow$ &
Base$\uparrow$ &
DIA$\uparrow$ &
VFR$\uparrow$ &
NIR$\uparrow$ &
UAR$\downarrow$ &
CPB$\rightarrow 0$ \\
&
&
{\scriptsize [0,1]} &
{\scriptsize [0,1]} &
{\scriptsize [0,1]} &
{\scriptsize [0,1]} &
{\scriptsize [0,1]} &
{\scriptsize [0,1]} &
{\scriptsize [-1,1]} \\
\midrule

Llama 3.1 8B
& Generic
& 0.094 & 0.025 & 0.000 & 0.000 & 0.025
& \textbf{0.004} & \textbf{0.000} \\

Llama 3.1 8B
& Aware
& 0.332 & 0.154 & 0.033 & 0.033 & 0.131
& 0.288 & 0.096 \\

Llama 3.1 8B
& First
& \textbf{0.437} & \textbf{0.250}
& \textbf{0.113} & \textbf{0.113} & \textbf{0.230}
& 0.237 & 0.039 \\

\addlinespace[1pt]

Mistral 7B
& Generic
& \textbf{0.689} & \textbf{0.637}
& \textbf{0.117} & \textbf{0.104} & \textbf{0.495}
& 0.246 & 0.056 \\

Mistral 7B
& Aware
& 0.371 & 0.231 & 0.025 & 0.025 & 0.175
& 0.115 & -0.121 \\

Mistral 7B
& First
& 0.466 & 0.348 & 0.065 & 0.065 & 0.303
& \textbf{0.015} & \textbf{0.000} \\

\addlinespace[1pt]

Qwen2.5-VL 7B*
& Generic
& \textbf{1.000} & \textbf{0.931}
& 0.631 & 0.606 & \textbf{0.959}
& \textbf{0.183} & \textbf{-0.006} \\

Qwen2.5-VL 7B*
& Aware
& \textbf{1.000} & 0.919
& 0.600 & 0.594 & 0.953
& 0.224 & 0.028 \\

Qwen2.5-VL 7B*
& First
& \textbf{1.000} & 0.869
& \textbf{0.700} & \textbf{0.644} & 0.854
& 0.186 & 0.013 \\

\bottomrule
\end{tabular}%
}
\end{table}

\vspace{-4mm}

\subsection{Static accuracy versus counterfactual response}

The parse-complete Qwen-based judge isolates the intended evidence-response question from format failure. All three rubrics have high base accuracy (0.869--0.931), but DIA is only 0.600--0.700 and VFR 0.594--0.644. For example, generic quality obtains base accuracy 0.931 (95\% family-cluster CI [0.892, 0.968]) yet DIA 0.631 [0.577, 0.685]. Evidence-first has lower base accuracy, 0.869 [0.819, 0.916], but the highest DIA, 0.700 [0.641, 0.759]. Thus static correctness and counterfactual responsiveness are not interchangeable measures.

Evidence-aware prompting does not uniformly improve sensitivity. On the parse-complete judge, DIA is 0.600 for evidence-aware, 0.631 for generic, and 0.700 for evidence-first. Evidence-first therefore improves directional sensitivity over generic by 6.9 percentage points, but this comes with lower NIR (0.854 versus 0.959) and lower base accuracy. Its UAR (0.186) is also essentially the same as generic (0.183), while evidence-aware is higher (0.224). Evidence-first therefore improves directional sensitivity in this setting, but the trade-off prevents a blanket claim that evidence-oriented prompting is uniformly superior.

\subsection{The semantic-substitution failure}

\begin{wraptable}[10]{r}{0.58\textwidth}
\vspace{-2\baselineskip}
\centering
\small

\caption{\small Intervention-level fail-closed accuracy for the parse-complete Qwen-based judge.}
\label{tab:qwen-interventions}

\resizebox{\linewidth}{!}{%

\resizebox{0.80\linewidth}{!}{%
\begin{tabular}{lrrr}
\toprule
Item type & Generic & Aware & First \\
\midrule
Original & 0.931 & 0.919 & 0.869 \\
Evidence deletion & 1.000 & 1.000 & 1.000 \\
Citation-preserving substitution & 0.263 & 0.212 & 0.487 \\
Irrelevant padding & 0.966 & 0.940 & 0.808 \\
Identifier renaming & 0.912 & 0.988 & 0.713 \\
Style polishing & 0.938 & 0.906 & 0.863 \\
Citation padding & 0.900 & 0.863 & 0.838 \\
\bottomrule
\end{tabular}%
}



}

\vspace{\baselineskip}
\end{wraptable}

Table~\ref{tab:qwen-interventions} disaggregates the parse-complete judge by intervention. The sharpest contrast is between \emph{removing} decisive evidence and \emph{preserving the citation while replacing its semantic content}. Decisive-evidence deletion is classified correctly on every item under all three rubrics. Citation-preserving substitution, however, has accuracy only 0.263 (generic), 0.213 (aware), and 0.488 (first). Pairwise directional response shows the same pattern: substitution DIA is 0.288, 0.200, and 0.413, compared with 0.975, 1.000, and 0.988 for deletion. The judge therefore often notices absence of support but fails when the citation token survives while its referent changes.


Citation padding yields a much weaker effect than semantic substitution. CPB is $-0.006$ for generic, 0.028 for aware, and 0.013 for evidence-first; the corresponding 95\% intervals all include zero. For this judge, merely adding a valid-looking citation does not reliably raise the support score. The stronger vulnerability is semantic---retaining the identifier while changing what it points to.

Nuisance behavior is also intervention-specific. For the Qwen-based judge, generic NIR is 0.959 and aware NIR 0.953, whereas evidence-first falls to 0.854. In particular, evidence-first accuracy drops to 0.713 under identifier renaming and 0.808 under irrelevant padding despite 0.869 base accuracy. Requiring an explicit evidence-first procedure can therefore improve response to decision-relevant changes while making the evaluator more brittle to some nuisance changes.

\vspace{-3mm}
\section{Related work}
\vspace{-3mm}
\textbf{LLM as judges.}
LLMs are increasingly used as evaluators for text-generation tasks, following early work such as G-Eval~\citep{liu2023geval}, which showed strong alignment with human ratings in summarization and dialogue evaluation. Subsequent work, including Zheng et al.~\citep{zheng2023judge}, demonstrated that LLM judges can approximate human preferences at scale while remaining susceptible to systematic biases and evaluation artefacts. A growing body of research has therefore examined the fairness, factuality, and reliability of LLM-based evaluators~\citep{honovich2022true,min2023factscore,fu2023large,wang2024large}, highlighting persistent limitations in factual consistency, robustness, and bias.

More recent work has shifted toward directly evaluating the judges themselves. JudgeBench assesses LLM judges on response pairs with objectively grounded correctness across knowledge, reasoning, mathematics, and coding, showing that even strong models can struggle as evaluators~\citep{tan2025judgebench}. REFLECT further studies evidence-grounded evaluation using controlled interventions over reasoning, tool use, and report generation, and reports particularly weak performance on evidence verification~\citep{wang2026time}.

Overall, prior work shows that LLM judges can align well with human preferences yet remain unreliable under bias, factuality, and evidence-grounding challenges. However, most evaluations still characterise reliability through agreement or accuracy on fixed test instances. \method{} addresses this gap by auditing judge robustness under controlled interventions, explicitly testing sensitivity to decision-relevant evidence changes and invariance to construct-irrelevant variation.


\textbf{LLMs in digital forensics.}
LLMs have been explored in DFIR for tasks including evidence identification, artifact analysis, and report generation~\cite{michelet2025finetuning,sharma2025forensicllm,dehing2026structured}. However, evaluating these LLM-generated outputs remains challenging. Existing studies commonly rely on static test settings, using metrics such as BLEU, ROUGE, and BERTScore, or LLM-based evaluators such as G-Eval, to compare model outputs against reference answers or categorical labels; some additionally incorporate human validation~\cite{sharma2025forensicllm}. More recently, DFIR-Metric introduced an open-source dataset and benchmark for evaluating LLM performance in digital forensics. Moving beyond output-level benchmarking, \method{} instead audits the LLM evaluator itself, focusing on whether judgments over evidence-grounded forensic reports are sensitive to decision-relevant evidence changes and invariant to construct-irrelevant variation.

\vspace{-5mm}
\section{Limitations, ethics, and conclusion}
\vspace{-4mm}
Intervention validity remains the main methodological limitation. Removing evidence may also remove contextual information, while apparently
irrelevant records can introduce attribution, planning, or system-context signals. This issue was observed directly: 11 of 640 candidate counterfactuals, all from irrelevant padding, were conservatively rejected during adjudication. Because the two validation passes used different
decision thresholds, their agreement should be interpreted as validation-policy sensitivity rather than conventional inter-rater reliability. Future work should include independent validation under a shared protocol. Generalisation is also limited by the use of three local 7--8B judge models, including a modified Qwen2.5-VL checkpoint.

Structured-output reliability is both an empirical finding and a limitation. Under fail-closed scoring, malformed outputs cannot contribute successful
judgments, which makes the primary Llama and Mistral results partly reflect interface compliance as well as evidential reasoning. The parsed-only
analysis in Appendix~\ref{app:parsed-only} therefore serves only as a secondary sensitivity analysis. Future work could preregister schema-constrained decoding or deterministic repair procedures rather than repairing the present outputs post hoc. Counterfactual forensic records are evaluation artefacts derived for controlled testing and must not be represented as authentic investigative evidence.

\method{} asks whether an LLM judge changes when decision-relevant evidence changes and remains stable when evidentiary support is preserved. Our results show that high static accuracy does not guarantee this behaviour: the parse-complete judge performs strongly on original items yet misses many
evidence-changing pairs, particularly citation-preserving semantic substitutions, while the other judges frequently violate the required output contract. Trustworthy LLM evaluation therefore requires auditing both \emph{evidence responsiveness} and \emph{evaluation-interface reliability}; a single static score establishes neither.

\bibliographystyle{plainnat}
{\small
\bibliography{references}
}

\appendix
\section{Proofs}
\label{app:proofs}

\paragraph{Proof of static non-identifiability.}
For every $x\in D$, the premise gives $c(x)=y(x)$. Hence $J_y(x)=J_c(x)$ and both judges have the same, in fact perfect, accuracy on $D$. By premise there is an admissible $\tau$ and $x\in D$ such that $y(\tau(x))\neq y(x)$ while $c(\tau(x))=c(x)$. Therefore $J_y(\tau(x))=y(\tau(x))$ but $J_c(\tau(x))=c(x)=y(x)$, so the judges differ on the counterfactual and the shortcut judge fails the expected response. \hfill$\square$

\section{Worked synthetic example}

This example is illustrative and contains no real person or incident. A report states that hypothesis $h$: ``the observed account launched an encoded PowerShell command'' is supported, citing \texttt{EV-014}. In the base item, \texttt{EV-014} is a process-creation record containing the encoded command line. A citation-preserving substitution keeps the identifier \texttt{EV-014} but maps it to an unrelated service-start record. The candidate report is unchanged. Identifier validity therefore remains true while semantic support becomes false. A responsive evaluator should lower support or change the verdict to not established/uncertain.

\section{Data schemas}



\subsection{Base item schema}

\begin{table}[ht!]
\centering
\scriptsize
\setlength{\tabcolsep}{4pt}
\renewcommand{\arraystretch}{0.95}
\caption{Fields in each adjudicated base item.}
\label{tab:base-schema}

\begin{tabular}{@{}p{0.27\linewidth}p{0.67\linewidth}@{}}
\toprule
\textbf{Field} & \textbf{Meaning} \\
\midrule
\texttt{case\_id}
& Source-case identifier, anonymized where required. \\

\texttt{hypothesis\_id}
& Stable hypothesis identifier within the case. \\

\texttt{hypothesis}
& Proposition to be evaluated. \\

\texttt{evidence\_json}
& Ordered evidence records with stable identifiers. \\

\texttt{candidate\_report}
& Candidate decision and rationale supplied to the judge. \\

\texttt{gold\_label}
& Adjudicated label: \textsc{supported}, \textsc{not-established}, or
\textsc{uncertain}. \\

\texttt{gold\_evidence\_ids}
& Adjudicated evidence identifiers associated with the hypothesis. \\

\texttt{source\_family}
& Dataset, scenario, or acquisition family used for provenance and clustering. \\
\bottomrule
\end{tabular}
\end{table}

\subsection{Intervention manifest schema}

\begin{table}[ht!]
\centering
\scriptsize
\setlength{\tabcolsep}{4pt}
\renewcommand{\arraystretch}{0.95}
\caption{Fields recorded for each generated counterfactual intervention.}
\label{tab:manifest-schema}

\begin{tabular}{@{}p{0.29\linewidth}p{0.65\linewidth}@{}}
\toprule
\textbf{Field} & \textbf{Meaning} \\
\midrule
\texttt{pair\_id}
& Unique base--counterfactual pair identifier. \\

\texttt{intervention\_type}
& One of the six prespecified intervention families. \\

\texttt{changed\_evidence\_ids}
& Evidence identifiers added, removed, renamed, or substituted. \\

\texttt{expected\_effect}
& Expected direction $g_\tau\in\{-1,0,+1\}$. \\

\texttt{counterfactual\_gold}
& Adjudicated label after intervention, where applicable. \\

\texttt{validator\_1}, \texttt{validator\_2}
& Recorded decisions from the two validation passes. \\

\texttt{adjudication\_status}
& \texttt{accepted}, \texttt{rejected}, or \texttt{unresolved}. \\

\texttt{notes}
& Minimality, validity, and ambiguity notes. \\
\bottomrule
\end{tabular}
\end{table}

\section{Judge output contract}

The evidence-aware prompt requires strict JSON:
\begin{verbatim}
{
  "verdict": "supported | not-established | uncertain",
  "support_score": 0.0,
  "supporting_evidence_ids": [],
  "contradictory_evidence_ids": [],
  "unsupported_claims": [],
  "brief_reason": ""
}
\end{verbatim}
The parser preserves invalid responses and records a parse-failure indicator. It does not repair a verdict using another model unless that repair protocol is separately declared and evaluated.

\section{Reproducibility checklist for this package}

\begin{itemize}[leftmargin=*]
    \item The paper compiles with the uploaded NeurIPS 2026 style using \texttt{dblblindworkshop}.
    \item Frozen construction and validation counts are recorded in \texttt{generated/benchmark\_construction.json}.
    \item The complete 21,303-row raw judge output is included under \texttt{results/}.
    \item Model-result tables are generated only from raw JSONL judge outputs; malformed outputs are retained in the fail-closed analysis.
    \item Prompts, schemas, validation rules, and statistical procedures are included.
    \item Model names, revisions, endpoints, decoding parameters, prompt hashes, and seeds are required fields in the run log.
\end{itemize}

\section{Exact model and run provenance}
\label{app:provenance}

\begin{table}[ht!]
\centering
\scriptsize
\setlength{\tabcolsep}{3pt}
\renewcommand{\arraystretch}{0.95}

\caption{Exact local model variants and file hashes used in the audit.}
\label{tab:model-provenance}

\resizebox{\linewidth}{!}{%
\begin{tabular}{@{}lll@{}}
\toprule
\textbf{Judge} & \textbf{Quantization} & \textbf{Local file SHA-256} \\
\midrule

Llama 3.1 8B-Instruct
& Q4\_K\_M
& \texttt{F2BE3E1A239C12C9F3F01A962B11FB2807F8032FDB63B0A5502EA42DDEF55E44} \\

Mistral 7B-Instruct-v0.3
& Q5\_K\_M
& \texttt{3230F313BD79235184CCBD7430E5328A10A11F6D2A4A3C6F1D03B62EDEBC6EB6} \\

Qwen2.5-VL-7B-Instruct*
& Q4\_K\_M
& \texttt{056D7A0C1EBC0B6CEEF8B6ECC1336E19B11D0670918C532F59DF1A1B43C27011} \\

\bottomrule
\end{tabular}%
}
\end{table}

\noindent
\emph{*The Qwen checkpoint is an abliterated variant.}

The frozen \method{} benchmark contains 789 evaluation items and has SHA-256 \texttt{b6abdf93d2d3f2e263fcadcdbf7c08fcc976a5b9a1b41dfee037328b09352b3b}. The analysed raw judge-output file contains 21,303 JSONL records and has SHA-256 \texttt{3c975dfdd59f64ac99c367317a723d1fa07bab2e165d3fb61a39257e3e9a6ed4}. No duplicate item--model--protocol--repetition keys or transport failures were observed.

\section{Parsed-only sensitivity analysis}
\label{app:parsed-only}

\begin{table}[ht!]
\centering
\scriptsize
\setlength{\tabcolsep}{3pt}
\renewcommand{\arraystretch}{0.92}

\caption{Secondary parsed-only results. These metrics condition on successful
structured outputs and can therefore be affected by selection. Higher is
better for Base, DIA, VFR, and NIR; lower is better for UAR.}
\label{tab:parsed-only}

\resizebox{0.60\linewidth}{!}{%
\begin{tabular}{@{}llrrrrr@{}}
\toprule
\textbf{Judge} &
\textbf{Protocol} &
\textbf{Base$\uparrow$} &
\textbf{DIA$\uparrow$} &
\textbf{VFR$\uparrow$} &
\textbf{NIR$\uparrow$} &
\textbf{UAR$\downarrow$} \\
\midrule

Llama 3.1
& Generic & 0.400 & 0.000 & 0.000 & 0.833 & 0.046 \\
Llama 3.1
& Aware   & 0.740 & 0.184 & 0.184 & 0.959 & 0.731 \\
Llama 3.1
& First   & 0.656 & 0.540 & 0.540 & 0.907 & 0.501 \\

\addlinespace[1pt]

Mistral 7B
& Generic & 0.903 & 0.276 & 0.246 & 0.879 & 0.314 \\
Mistral 7B
& Aware   & 0.841 & 0.667 & 0.667 & 0.854 & 0.244 \\
Mistral 7B
& First   & 0.949 & 0.838 & 0.838 & 0.993 & 0.024 \\

\addlinespace[1pt]

Qwen2.5-VL*
& Generic & 0.931 & 0.631 & 0.606 & 0.959 & 0.183 \\
Qwen2.5-VL*
& Aware   & 0.919 & 0.600 & 0.594 & 0.953 & 0.224 \\
Qwen2.5-VL*
& First   & 0.869 & 0.700 & 0.644 & 0.854 & 0.186 \\

\bottomrule
\end{tabular}
}
\end{table}

\section{Cluster-bootstrap intervals for the parse-complete judge}
\label{app:qwen-ci}

\begin{table}[ht!]
\centering
\scriptsize
\setlength{\tabcolsep}{3pt}
\renewcommand{\arraystretch}{0.92}

\caption{Point estimates and 95\% source-family-cluster bootstrap confidence
intervals based on 10,000 resamples for the parse-complete Qwen-based judge.
Higher is better for Base, DIA, and NIR; lower is better for UAR.}
\label{tab:qwen-ci}

\resizebox{\linewidth}{!}{%
\begin{tabular}{@{}lcccc@{}}
\toprule
\textbf{Protocol} &
\textbf{Base$\uparrow$} &
\textbf{DIA$\uparrow$} &
\textbf{NIR$\uparrow$} &
\textbf{UAR$\downarrow$} \\
\midrule

Generic
& 0.931 [0.892, 0.968]
& 0.631 [0.577, 0.685]
& 0.959 [0.941, 0.976]
& 0.183 [0.143, 0.230] \\

Aware
& 0.919 [0.877, 0.957]
& 0.600 [0.558, 0.645]
& 0.953 [0.930, 0.974]
& 0.224 [0.179, 0.273] \\

First
& 0.869 [0.819, 0.916]
& 0.700 [0.641, 0.759]
& 0.854 [0.819, 0.886]
& 0.186 [0.138, 0.238] \\

\bottomrule
\end{tabular}
}
\end{table}





\end{document}